\documentclass[runningheads]{llncs}

\usepackage[T1]{fontenc}
\usepackage{graphicx}
\usepackage{amsmath,amssymb}
\usepackage{booktabs}
\usepackage{multirow}
\usepackage{xcolor}
\usepackage{cite}
\usepackage[hidelinks]{hyperref}

\ifdefined\XeTeXversion\else
  \IfFileExists{latexml.sty}{\usepackage{latexml}}{}
\fi
\makeatletter
\@ifundefined{iflatexml}{\newif\iflatexml}{}
\iflatexml
  \ifdefined\lx@add@keywords
    \renewcommand{\keywords}[1]{\lx@add@keywords[name={Keywords}]{#1}}
  \else
    \ifdefined\@add@frontmatter
      \renewcommand{\keywords}[1]{\@add@frontmatter{ltx:keywords}{\textbf{Keywords:} #1}}
    \fi
  \fi
  \def\ackname{Acknowledgments.}
  \def\discintname{Disclosure of Interests.}
\fi
\makeatother

\newcommand{\restaurant}{{\normalfont\textsc{Restaurant}}}
\newcommand{\laptop}{{\normalfont\textsc{Laptop}}}

\hypersetup{pdftitle={Opinion as Prior: Supervised VA Prediction for DimASQP},
  pdfauthor={Yaoshuo Wu, Haiqin Yang, Zhong Ming}}
\makeatletter
\def\ps@authormanuscript{%
  \let\@oddhead\@empty\let\@evenhead\@empty
  \def\@oddfoot{\parbox[t]{\textwidth}{\normalfont\footnotesize
    \hrule height .3pt\vspace{4pt}%
    \raggedright\urlstyle{same}
    This version of the contribution has been accepted for publication, after peer review
    but is not the Version of Record and does not reflect post-acceptance improvements,
    or any corrections. The Version of Record is available online at:
    \url{https://doi.org/10.1007/978-981-92-8233-3_38}.
    Use of this Accepted Version is subject to the publisher's Accepted Manuscript
    terms of use\par\noindent
    \mbox{\fontsize{7}{8}\selectfont\href{https://www.springernature.com/gp/open-research/policies/accepted-manuscript-terms}{https://www.springernature.com/gp/open-research/policies/accepted-manuscript-terms}}}}%
  \let\@evenfoot\@oddfoot}
\makeatother

\begin{document}
\lefthyphenmin=2\relax\righthyphenmin=3\relax

\title{Opinion as Prior: Supervised VA Prediction for DimASQP}
\titlerunning{Opinion as Prior: Supervised VA Prediction for DimASQP}

\iflatexml
\author{Yaoshuo Wu\inst{1}\email{yaoshuowu75@gmail.com} \and
Haiqin Yang\inst{1,3,4}\orcidID{0000-0001-5453-476X}\email{yanghaiqin@sztu.edu.cn} \and
Zhong Ming\inst{2,1}\email{mingz@szu.edu.cn}}
\else
\author{Yaoshuo Wu\inst{1} \and Haiqin Yang\inst{1, 3, 4}\thanks{Corresponding author.}\orcidID{0000-0001-5453-476X} \and Zhong Ming\inst{2,1}\thanks{Corresponding author.}}
\fi
\authorrunning{Y. Wu et al.}
\institute{Shenzhen Technology University, 518118 Shenzhen, China
\and
Guangdong Laboratory of Artificial Intelligence and Digital Economy (Shenzhen), 518107 Shenzhen, China
\and Guangdong Engineering Technology Research Center of Edge Intelligence, Shenzhen, China \and
Institute of Global Sci-Tech Strategy and Security Studies, IGSSS-SZTU, Shenzhen, China
\iflatexml\else
\\
\email{yaoshuowu75@gmail.com, yanghaiqin@sztu.edu.cn, mingz@szu.edu.cn}%
\fi
}

\maketitle
\thispagestyle{authormanuscript}\enlargethispage{4pt}

\begin{abstract}
Aspect-based sentiment analysis increasingly represents sentiment as continuous Valence-Arousal (VA) values rather than discrete polarity. In Dimensional Aspect Sentiment Quad Prediction (DimASQP), this raises the evaluation bar: the official Continuous F1 metric discounts every correctly extracted quadruplet by its VA error. Existing token-pair matrix extractors predict VA at token positions, which is misaligned with quadruplet-level evaluation and lets the opinion expression influence VA only implicitly. In this paper, we propose \textbf{opinion-prior supervision}, an auxiliary objective that trains a VA prior computed from the opinion span directly against the gold labels, and instantiate it as the \textbf{Opinion-Guided VA head}, which adds a gated aspect-opinion residual to this prior. A controlled ablation attributes the gain to the supervision signal rather than to the prior-residual decomposition. With the extraction architecture held fixed, we compare the VA heads on the quadruplets that all three match. The Opinion-Guided head reduces Euclidean VA error relative to the token-level baseline by $3.4\%$ on \restaurant{} and $7.5\%$ on \laptop{}, with gains concentrated on short opinion expressions.

\iflatexml
\keywords{Opinion-Prior Supervision \textperiodcentered{} Dimensional Aspect Sentiment Quad Prediction \textperiodcentered{} Valence-Arousal Prediction \textperiodcentered{} VA Quality Evaluation}
\else
\keywords{Opinion-Prior Supervision \and Dimensional Aspect Sentiment Quad Prediction \and Valence-Arousal Prediction \and VA Quality Evaluation}
\fi
\end{abstract}
\iflatexml
\noindent Haiqin Yang and Zhong Ming are the \textbf{corresponding authors}.\par

\noindent This version of the contribution has been accepted for publication, after peer review
but is not the Version of Record and does not reflect post-acceptance improvements,
or any corrections. The Version of Record is available online at:
\url{https://doi.org/10.1007/978-981-92-8233-3_38}.
Use of this Accepted Version is subject to the publisher's Accepted Manuscript
terms of use \url{https://www.springernature.com/gp/open-research/policies/accepted-manuscript-terms}\par
\fi
\setlength{\emergencystretch}{1.2em}

\section{Introduction}
\label{sec:intro}

Aspect-Based Sentiment Analysis (ABSA) aims to identify fine-grained sentiment toward specific aspects in text~\cite{pontiki2016semeval,zhang2024llm}. Conventional ABSA represents that sentiment as a discrete polarity (positive, negative, neutral), a view that cannot distinguish ``\emph{amazing}'' from ``\emph{acceptable}'': both are positive, yet they differ in emo\-tional intensity. Dimensional Aspect-Based Sentiment Analysis (DimABSA)~\cite{lee2024sighandimabsa,dimabsa2026} replaces the polarity label with two continuous scores from the Valence-Arousal (VA) model of affective psychology~\cite{russell1980circumplex}: \emph{valence} $V$, how pleasant the sentiment is, and \emph{arousal} $A$, how activated it is, both on a $[1,9]$ scale.

Its most demanding formulation, \textbf{Dimensional Aspect Sentiment Quad Prediction (DimASQP)}, requires extracting quadruplets $(a, c, o, \langle V, A \rangle)$: aspect term, aspect category, opinion expression, and continuous VA values. The official metric, Continuous F1 (cF1)~\cite{dimabsa2026}, penalizes VA error directly: each correctly extracted quadruplet earns a score that is discounted by the Euclidean distance between predicted and gold VA in Eq.~\eqref{eq:ctp}. A system that extracts every quadruplet but predicts VA poorly therefore still scores low, which makes VA quality \emph{part of the task objective} rather than an auxiliary concern.

\begin{figure}[t]
    \centering
    \includegraphics[width=11cm]{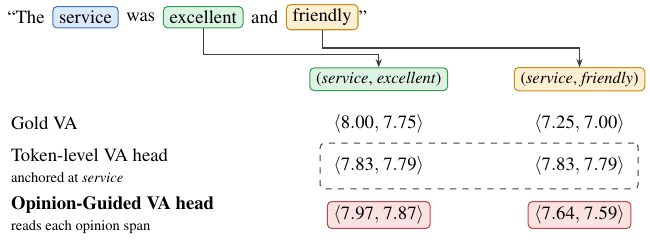}
    \caption{Two quadruplets sharing one aspect: the token-level head is anchored at the aspect and predicts the same VA for both, while the Opinion-Guided head reads each opinion span (\restaurant{} test set, five-seed means).}
    \label{fig:example}
\end{figure}

\paragraph{Illustrative example.} In Fig.~\ref{fig:example}, two quadruplets share the same aspect, \emph{service}, but carry different opinions, and a token-level head anchored to \emph{service} predicts the same VA for both in every seed. Such cases are common: 905 of the 2,129 \restaurant{} test quadruplets (42.5\%) share their aspect with a differently worded opinion, and in 19\% of the groups they form, the gold valence spans more than one point, reaching 5.5 in the widest case. It is the opinion, rather than the aspect, that distinguishes these quadruplets, motivating our treatment of the opinion span as an explicit, supervised VA prior.

Existing token-pair methods~\cite{zhou2023oneasqp} nevertheless treat VA as a secondary output predicted at the \emph{token level}, which is misaligned with the task in two ways. \textbf{Granularity mismatch}: cF1 scores VA per quadruplet, but a token-level prediction is tied to a single position, so quadruplets that share that position must share one VA. \textbf{Missing opinion grounding}: the opinion expression is the main lexical carrier of sentiment, yet a token-level head cannot ground VA in it and has to infer the opinion-VA relationship from co-occurrence. Conditioning VA on the aspect-opinion span pair resolves the granularity mismatch; grounding VA in the opinion takes supervision on top of it, and adding a prior loss to Span-Pair lowers VA error further (Sec.~\ref{sec:ablation}).

We therefore propose \textbf{opinion-prior supervision}, an auxiliary training objective that trains a VA prior computed from the opinion span directly against the gold VA labels, making the opinion-VA mapping an explicit learning target. We instantiate it as an \textbf{Opinion-Guided (OG) VA head} that decomposes VA prediction into a supervised opinion-derived prior and an aspect-opinion residual that corrects it. Our controlled ablation, which crosses the decomposition with the prior loss, shows that the supervision signal is the dominant driver: adding the prior loss to Span-Pair alone (SP+Prior) achieves nearly the same VA reduction as the full Opinion-Guided head, while the decomposition alone accounts for less of it.

In summary, our contributions are threefold:
\begin{itemize}
\setlength{\itemsep}{1pt}\setlength{\parskip}{0pt}
    \item \textbf{Opinion-prior supervision.} We identify the granularity misalignment between token-level VA prediction and quadruplet-level evaluation, and propose an auxiliary objective that supervises an opinion-derived VA prior, instantiated as the Opinion-Guided VA head: a directly supervised prior path plus a context residual scaled by a learnable gate.
    \item \textbf{Consistent VA-error reduction.} On both English domains, Opinion-Guided attains the lowest mean Euclid, reducing the error of the token-level baseline by $3.4\%$ (\restaurant{}) and $7.5\%$ (\laptop{}) on population-controlled quadruplet sets; its margin over Span-Pair is small and domain-dependent.
    \item \textbf{Evidence on the source of the gain.} We argue that Euclidean VA error, not cF1, more directly reflects VA quality, and show via a controlled ablation that the supervision signal, not the decomposition, drives the gain.
\end{itemize}

\section{Related Work}
\label{sec:related}

\paragraph{Aspect Sentiment Quad Prediction.}

Aspect Sentiment Quad Prediction~\cite{cai2021acos} requires extracting all $(a, c, o, s)$ quadruplets. Generative approaches~\cite{zhang2021paraphrase,mao2022seq2path,gou2023mvp,bai2024bvsp} and extractive methods~\cite{zhou2023oneasqp,su2025gridtag,zhou2024spanpair} have both advanced the task, as have related structured-extraction problems such as relation triplet extraction~\cite{DBLP:conf/acl/XuYZWD24}. However, all existing ASQP methods treat $s$ as a discrete polarity label; our work extends the extractive framework to the \emph{dimensional} setting, where $s$ is a continuous VA score.

\paragraph{Dimensional Sentiment Analysis.}

Dimensional sentiment rests on the VA circumplex model~\cite{russell1980circumplex}, operationalized through word-level norms~\cite{warriner2013norms,mohammad2018obtaining} and corpus-level resources such as EmoBank~\cite{buechel2017emobank}. Aspect-level dimensional sentiment was formalized as a shared task at SIGHAN~2024~\cite{lee2024sighandimabsa}, where HITSZ-HLT~\cite{hitszSighan2024} won with a hybrid BERT-LLM pipeline and CCIIPLab~\cite{clspanSighan2024} improved span representations with contrastive learning; SemEval-2026 DimABSA~\cite{dimabsa2026} extended the setting to English and multilingual data, including LLM-based systems~\cite{scsg2026}. The baselines reported for these benchmarks are LLM-based~\cite{dimabsa2026}, yet fine-tuned encoders remain competitive on structured sentiment tasks~\cite{zhang2024llm}. We therefore target the \emph{VA prediction component} inside an encoder-based extractor, which is orthogonal to LLM prompting and to contrastive representation learning~\cite{mukherjee2023contraste,clspanSighan2024}.

\paragraph{Opinion--Sentiment Relationship.}

Opinion expressions are well-established carriers of aspect-level sentiment~\cite{fan2019target,li2019unified}. Our work extends this insight to the dimensional setting: where that line of work treats opinion representations as auxiliary signals for discrete polarity, we use them as explicit VA priors with dedicated supervision.

\section{Problem Definition}
\label{sec:problem}

Given an input text $\mathbf{x} = (x_1, x_2, \ldots, x_n)$, the DimASQP task requires extracting a set of quadruplets $\mathcal{Q} = \{(a_i, c_i, o_i, \langle V_i, A_i \rangle)\}_{i=1}^{|\mathcal{Q}|}$, where $a_i$ and $o_i$ are an aspect term and an opinion expression, each a span of $\mathbf{x}$ or \texttt{NULL} when implicit, $c_i \in \mathcal{C}$ is an aspect category from a predefined taxonomy, and $V_i, A_i \in [1,9]$ are the valence and arousal scores of the quadruplet.

\paragraph{Metric.} The official metric, Continuous F1 (cF1), matches predicted and gold quadruplets by exact string match on $(a, c, o)$ and computes a continuous true-positive score for each matched pair as:
\begin{equation}
    \text{cTP} = \max\left(0,\; 1 - \frac{\sqrt{(V_p - V_g)^2 + (A_p - A_g)^2}}{\sqrt{128}}\right),
    \label{eq:ctp}
\end{equation}
where $(V_p, A_p)$ and $(V_g, A_g)$ are the predicted and gold VA of that pair, written $\hat{\mathbf{y}}$ and $\mathbf{y}$ in Sec.~\ref{sec:method}, and $\sqrt{128}=8\sqrt{2}$ is the largest distance attainable in $[1,9]^2$. Perfect VA yields $\text{cTP}=1$ and the largest distance yields $\text{cTP}=0$; most matched quadruplets fall strictly between, so even correctly extracted quadruplets are penalized by VA inaccuracy. cF1 is the harmonic mean of $\text{cPrec} = \sum\text{cTP}/(|\text{TP}| + |\text{FP}|)$ and $\text{cRec} = \sum\text{cTP}/(|\text{TP}| + |\text{FN}|)$, where TP, FP and FN count matched, spurious and missed quadruplets. Because cF1 conflates extraction and VA quality, we additionally report, on the set $\mathcal{M}$ of matched quadruplets, \textbf{Euclid}, the mean distance $\lVert\hat{\mathbf{y}}-\mathbf{y}\rVert_2$, together with the mean absolute errors V-MAE and A-MAE, which keep a gain on one dimension from being hidden by the other. They isolate VA quality from extraction accuracy, although $\mathcal{M}$ itself is extraction-selected.

\section{Method}
\label{sec:method}

\begin{figure}[t]
    \centering
    \includegraphics[width=\textwidth]{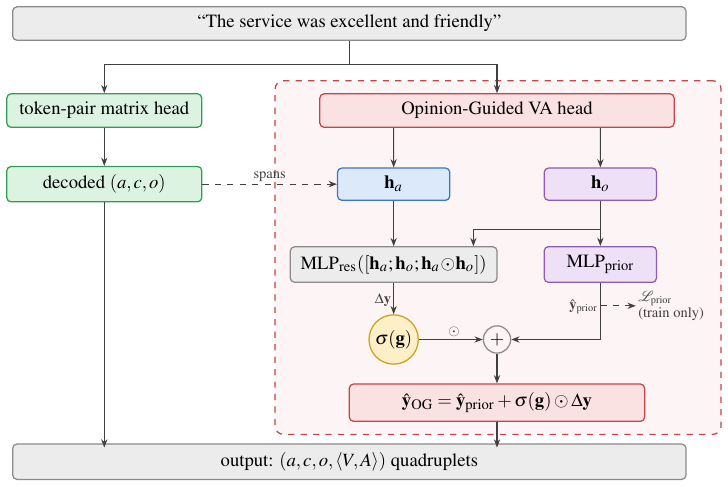}
    \caption{Architecture overview. The encoder feeds the token-pair matrix head on the left and the Opinion-Guided VA head on the right, which pools the decoded spans by Eq.~\eqref{eq:pool} and adds the gated residual of Eqs.~\eqref{eq:residual} and~\eqref{eq:og} to the opinion prior of Eq.~\eqref{eq:prior}. The auxiliary loss $\mathcal{L}_{\text{prior}}$ in Eq.~\eqref{eq:og_loss} is used in training only. %
    }
    \label{fig:architecture}
\end{figure}

\paragraph{Overview.}
We adopt One-ASQP~\cite{zhou2023oneasqp} as the backbone because it decodes a quadruplet in one stage while keeping sentiment in a separate head, so the VA head can be replaced without touching extraction; it is the only design variable in this paper. Fig.~\ref{fig:architecture} shows the resulting system: a pre-trained encoder, a token-pair matrix head that extracts aspects, opinions and categories, and an Opinion-Guided VA head that predicts VA over the decoded span pairs.

\paragraph{Base architecture.}
Given input text $\mathbf{x}$, a shared encoder, e.g., DeBERTa-v3-base~\cite{he2021deberta,he2021debertav3}, produces contextualized representations $\mathbf{h} \in \mathbb{R}^{n \times d}$, where $n$ is the number of tokens and $d$ the hidden size. The matrix head applies EfficientGlobalPointer~\cite{su2022globalpointer} with Rotary Position Embedding~\cite{su2024rope} to three token-pair tables, which pair the two span starts (\texttt{BA-BO}), the two span ends (\texttt{EA-EO}), and the aspect start with the opinion end together with the category $c \in \mathcal{C}$ (\texttt{BA-EO-}$c$); decoding them jointly yields the two spans and the category of a quadruplet. Following One-ASQP~\cite{zhou2023oneasqp}, we add an auxiliary sentence-level category classifier and FGM adversarial training~\cite{miyato2017fgm}.

\paragraph{VA prediction heads.}
\label{sec:va}
We compare three VA heads under the same extractor.  For a decoded quadruplet with aspect span $(i_a^s, i_a^e)$ and opinion span $(i_o^s, i_o^e)$, span representations are mean-pooled:
\begin{equation}
    \mathbf{h}_a = \frac{1}{i_a^e - i_a^s + 1}\sum_{j=i_a^s}^{i_a^e} \mathbf{h}_j, \quad
    \mathbf{h}_o = \frac{1}{i_o^e - i_o^s + 1}\sum_{j=i_o^s}^{i_o^e} \mathbf{h}_j.
    \label{eq:pool}
\end{equation}
Below, $\sigma$ is the sigmoid, $[\cdot\,;\cdot]$ denotes concatenation and $\odot$ the element-wise product, and each $\text{MLP}$ is a small feed-forward network with one or two hidden layers (256 units in $\text{MLP}_{\text{prior}}$; 256 and 128 in $\text{MLP}_{\text{sp}}$ and $\text{MLP}_{\text{res}}$).

\subsubsection{Baselines.}
\emph{Position VA} is the token-level baseline: at every token $t$ it predicts $\hat{\mathbf{y}}_{\text{pos}}=\sigma(\text{MLP}_{\text{pos}}(\mathbf{h}_t))\cdot 8+1$, where the affine map $\sigma(\cdot)\cdot 8+1$ sends $(0,1)$ onto the VA range $[1,9]$, and is supervised on the tokens of the gold aspect span. A decoded quadruplet reads VA from its aspect start token, so quadruplets sharing an aspect receive identical VA. \emph{Span-Pair VA} conditions on the aspect-opinion pair:
\begin{equation}
    \hat{\mathbf{y}}_{\text{sp}} = \sigma\big(\text{MLP}_{\text{sp}}([\mathbf{h}_a;\; \mathbf{h}_o;\; \mathbf{h}_a \odot \mathbf{h}_o])\big) \cdot 8 + 1.
    \label{eq:spanpair}
\end{equation}
This setting resolves the granularity mismatch but treats both spans symmetrically, ignoring the asymmetric role of the opinion expression as the main lexical carrier of sentiment.

\subsubsection{Opinion-Guided VA.}
We take the opinion span as the primary source of VA and decompose VA prediction into an opinion prior, a context residual, and a gated combination:
\begin{align}
    \hat{\mathbf{y}}_{\text{prior}} &= \sigma\big(\text{MLP}_{\text{prior}}(\mathbf{h}_o)\big) \cdot 8 + 1, \label{eq:prior}\\
    \Delta\mathbf{y} &= 4\tanh\big(\text{MLP}_{\text{res}}([\mathbf{h}_a;\; \mathbf{h}_o;\; \mathbf{h}_a \odot \mathbf{h}_o])\big), \label{eq:residual}\\
    \hat{\mathbf{y}}_{\text{OG}} &= \hat{\mathbf{y}}_{\text{prior}} + \sigma(\mathbf{g}) \odot \Delta\mathbf{y}. \label{eq:og}
\end{align}
The bound and the gate both protect the prior: an unbounded, ungated correction could override it, and supervising the prior would then leave no trace at inference. The factor 4 in Eq.~\eqref{eq:residual} therefore limits the correction to $(-4,4)$, half of the 8-point VA range in either direction, and the learnable gate $\mathbf{g} \in \mathbb{R}^2$ decides how much of it to apply, with one value per dimension so that valence and arousal can be corrected by different amounts. It is initialized to $0.5$, so $\sigma(\mathbf{g})\approx0.62$ at the start of training. Unlike the sigmoid-bounded heads, the sum in Eq.~\eqref{eq:og} can leave $[1,9]$, so $\hat{\mathbf{y}}_{\text{OG}}$ is clamped to that range. %

This makes the opinion-VA mapping explicit and directly supervisable: the prior path predicts VA from the opinion alone, while the residual path absorbs aspect-specific deviation. It differs from generic multi-task learning in that the auxiliary objective applies the \emph{same} VA target to the opinion sub-span, following the observation that opinion expressions are the main lexical carriers of sentiment. The exception is an implicit opinion: following One-ASQP, implicit (\texttt{NULL}) aspects and opinions are mapped to the \texttt{[SEP]} token at position~1, so the prior then has no opinion wording to read and this inductive bias does not apply. %

\paragraph{Training objective.}
\label{sec:training}
We fine-tune the model by minimizing a weighted sum of three losses:
\begin{equation}
    \mathcal{L} = \lambda_1 \mathcal{L}_{\text{matrix}} + \lambda_2 \mathcal{L}_{\text{cls}} + \lambda_3 \mathcal{L}_{\text{VA}},
    \label{eq:loss}
\end{equation}
where $\mathcal{L}_{\text{matrix}}$ is the multi-label categorical cross-entropy of the matrix head~\cite{su2022globalpointer}, $\mathcal{L}_{\text{cls}}$ is the binary cross-entropy of the sentence-level category classifier, $\mathcal{L}_{\text{VA}}$ is the squared error $\lVert\hat{\mathbf{y}}-\mathbf{y}\rVert_2^2$ averaged over the gold quadruplets of a batch, the square of the distance that cTP uses in Eq.~\eqref{eq:ctp}, and the fixed weights $\lambda_1,\lambda_2,\lambda_3$ balance extraction, category classification and VA regression losses, with the values given in Sec.~\ref{sec:setup}. For Position VA the average runs over the tokens of the gold aspect span instead. For the Opinion-Guided head, opinion-prior supervision adds the same loss on the prior, so $\mathcal{L}_{\text{VA}}$ in Eq.~\eqref{eq:loss} becomes
\begin{equation}
    \mathcal{L}_{\text{VA}}^{\text{OG}} = \mathcal{L}_{\text{VA}}(\hat{\mathbf{y}}_{\text{OG}}, \mathbf{y}) + \lambda_p \mathcal{L}_{\text{VA}}(\hat{\mathbf{y}}_{\text{prior}}, \mathbf{y}),
    \label{eq:og_loss}
\end{equation}
so the prior is supervised with effective weight $\lambda_3\lambda_p$. Setting $\lambda_p=0$ leaves the prior unsupervised, and adding the same prior term to the Span-Pair loss gives SP+Prior (Sec.~\ref{sec:ablation}). Training uses gold span positions; inference uses predicted spans from the matrix head.

\section{Experiments}
\label{sec:exp}

\subsection{Datasets and Setup}
\label{sec:setup}

We conduct experiments on the DimABSA 2026~\cite{dimabsa2026} English benchmarks.  Dataset statistics are given in Table~\ref{tab:datasets}.  Each configuration is run with five seeds, and all loss weights and hyperparameters are fixed across methods and seeds.  Results are reported on the held-out test set of each domain. The extraction threshold of each run was chosen by sweeping it on the test split and keeping the cF1 maximum, separately per method and seed, so absolute scores are optimistic; Sec.~\ref{sec:conclusion} returns to this.

\paragraph{Implementation details.} Table~\ref{tab:datasets} lists the settings shared by all runs, including the discriminative learning rates for the encoder and the task heads, and a batch size of 4 with gradient accumulation 8, for an effective batch of 32. The token-pair head uses multiplicative scoring with head size 256, dropout 0.1 and maximum sequence length 128. We optimize with \textbf{AdamW} at weight decay 0.01 and $\epsilon=10^{-8}$, clip gradients at 1.0, apply FGM adversarial training on the embedding layer, and reduce the learning rate on a plateau of the development score by a factor of 0.9 with patience 2 and floor $10^{-5}$. In Eq.~\eqref{eq:loss}, $\lambda_1=1.0$ weights the matrix loss and $\lambda_2=\lambda_3=0.5$ the category classifier and the VA regression; Eq.~\eqref{eq:og_loss} sets $\lambda_p=0.3$ in every run, as Sec.~\ref{sec:lambda} discusses. Training runs for at most 200 epochs. A single run takes approximately 3--4 hours on one NVIDIA RTX 4060 Laptop GPU. PyTorch implementations of all three VA prediction heads are publicly available at \url{https://github.com/Potato0705/DimASQP}.

\begin{table}[t]
\centering\small
\caption{Dataset statistics and training hyperparameters (fixed across all methods and seeds).}
\label{tab:datasets}
\iflatexml\else
\vspace{2pt}
\begin{minipage}[t]{0.45\linewidth}
\centering
\fi
\begin{tabular}[t]{@{}lr@{\hspace{12pt}}r@{}}
\toprule
\textbf{Split} & \textbf{\restaurant{}} & \textbf{\laptop{}} \\
\midrule
Train          & 2{,}284 & 4{,}076 \\
Dev            &     200 &     200 \\
Test (sents.)  & 1{,}000 & 1{,}000 \\
Test (quads)   & 2{,}129 & 1{,}975 \\
\bottomrule
\end{tabular}
\iflatexml
\\[6pt]
\else
\end{minipage}%
\hfill
\begin{minipage}[t]{0.51\linewidth}
\centering
\fi
\begin{tabular}[t]{@{}lr@{}}
\toprule
\textbf{Hyperparameter} & \textbf{Value} \\
\midrule
Encoder                         & DeBERTa-v3-base \\
Encoder LR                      & $10^{-5}$ \\
Task-head LR                    & $3{\times}10^{-5}$ \\
Batch / accum.                  & 4 / 8 \\
Early stop                      & 20 epochs \\
$\lambda_1$/$\lambda_{2,3}$     & 1.0 / 0.5 \\
$\lambda_p$                     & 0.3 \\
Adv.\ training                  & FGM \\
Precision                       & FP32 \\
\bottomrule
\end{tabular}
\iflatexml\else
\end{minipage}
\fi
\end{table}

\subsection{Main Results}
\label{sec:mainresults}

Opinion-Guided attains the lowest VA error in both domains: scored on a population of quadruplets that all three heads match, it reduces Euclid against the token-level Position head by $3.4\%$ on \restaurant{} and $7.5\%$ on \laptop{}, while cF1 moves by less than one point. Table~\ref{tab:main} gives the full results over five seeds. We read {\bf Euclid} as the primary VA-quality metric because cF1 combines extraction with VA quality, so a VA gain is diluted when the extractor is held fixed.

\begin{table}[t]
\centering\small
\caption{VA quality on the English test sets; mean$\pm$std over five seeds. Each head is scored on its own matched set $\mathcal{M}$. The two $\Delta$ values give the percentage change in Euclid against Position, first on that head's own $\mathcal{M}$ and then on the quadruplets all three heads match. $p$: one-tailed paired $t$-test over seeds on each head's own $\mathcal{M}$.}
\label{tab:main}
\setlength{\tabcolsep}{3.5pt}
\begin{tabular}{@{}l cccc cc@{}}
\toprule
\textbf{Method} & \textbf{cF1} & \textbf{Euclid} & \multicolumn{2}{c}{\textbf{MAE}} & $\Delta$ & $p$ \\
\cmidrule(lr){4-5}
                &              &                 & \textbf{V} & \textbf{A} & & \\
\midrule
\multicolumn{7}{@{}l}{\restaurant{} (1{,}000 test sents., 2{,}129 gold quads; mean $|\mathcal{M}|\!\approx\!1{,}168$)} \\[2pt]
\quad Position                & 0.558{\scriptsize$\pm$0.008} & 0.884{\scriptsize$\pm$0.035} & 0.560 & 0.628 & ---              & ---   \\
\quad Span-Pair               & 0.565{\scriptsize$\pm$0.007} & 0.877{\scriptsize$\pm$0.044} & 0.537 & 0.643 & $-$0.7 / $-$0.8 & .417  \\
\quad \textbf{Opinion-Guided} & \textbf{0.567}{\scriptsize$\pm$\textbf{0.004}} & \textbf{0.852}{\scriptsize$\pm$\textbf{0.027}} & \textbf{0.524} & \textbf{0.620} & $-$3.6 / $-$3.4 & \textbf{.046} \\
\midrule
\multicolumn{7}{@{}l}{\laptop{} (1{,}000 test sents., 1{,}975 gold quads; mean $|\mathcal{M}|\!\approx\!422$)} \\[2pt]
\quad Position                & 0.248{\scriptsize$\pm$0.026} & 0.839{\scriptsize$\pm$0.039} & 0.536 & 0.589 & ---              & ---   \\
\quad Span-Pair               & \textbf{0.257}{\scriptsize$\pm$\textbf{0.018}} & 0.807{\scriptsize$\pm$0.022} & 0.495 & 0.581 & $-$3.8 / $-$7.3 & .113  \\
\quad \textbf{Opinion-Guided} & 0.251{\scriptsize$\pm$0.017} & \textbf{0.772}{\scriptsize$\pm$\textbf{0.041}} & \textbf{0.473} & \textbf{0.557} & $-$8.1 / $-$7.5 & \textbf{.046} \\
\bottomrule
\end{tabular}
\end{table}

\paragraph{VA evidence is consistent; cF1 is secondary.}
On each head's own matched set, Opinion-Guided reduces Euclid relative to Position VA by $3.6\%$ on \restaurant{} and $8.1\%$ on \laptop{} ($p=0.046$ for both); the comparisons with Span-Pair are directionally consistent but not significant ($p=0.18$ / $0.09$). Because these matched sets differ across heads, we treat the population-controlled comparison below as the primary estimate.

The cF1 differences are much smaller. On \restaurant{}, the mean cF1 values are 0.558, 0.565, and 0.567 for Position, Span-Pair, and Opinion-Guided, respectively. This is expected because cF1 combines extraction and VA quality. With $\mathrm{cTP}=1-\lVert\hat{\mathbf{y}}-\mathbf{y}\rVert_2/\sqrt{128}$ and $\sqrt{128}\approx11.3$, a Euclid improvement of $0.03$--$0.07$ changes the matched-quadruplet contribution by only approximately $0.3$--$0.6\%$, while unmatched quadruplets receive no VA credit. Thus, closing the overall cF1 gap would require improvements in extraction, which is outside the scope of the VA head studied here.

\paragraph{Population-controlled comparison.} The main table evaluates each head on its own matched set $\mathcal{M}$, which varies across systems and seeds because matching depends on extraction success. To control for this population difference, we re-score all heads on the per-seed intersection of their matched sets, which gives the second value in the $\Delta$ column of Table~\ref{tab:main}. The mean intersection sizes are 1,062 and 255 for \restaurant{} and \laptop{}, respectively.

On this common population, the \restaurant{} ordering remains unchanged (0.872/\allowbreak 0.865/\allowbreak 0.842), although the seed-level test becomes less conclusive ($p=0.070$). The \laptop{} results separate more clearly (0.804/\allowbreak 0.746/\allowbreak 0.744, $p<0.001$), while the apparent OG-over-Span-Pair advantage disappears ($-0.005$, $p=0.40$). This suggests that part of the per-head difference in Table~\ref{tab:main} reflects extraction coverage rather than VA quality.

Quadruplets from the same sentence are not independent, so we bootstrap by resampling sentences ($10^4$ replicates) for population-level uncertainty estimates. The OG-versus-Position differences are $-0.030$ [$-0.050,-0.011$] and $-0.061$ [$-0.098,-0.027$] for \restaurant{} and \laptop{}, respectively, with both intervals excluding zero. Two floors show how much of the VA signal has to be learned at all: scored on the same common set, a constant predictor and a training-set opinion-string lookup reach Euclid 1.560/1.956 and 1.027/0.869 (\restaurant{}/\laptop{}); the lookup is a strong floor because the opinion string of $78\%$ and $92\%$ of these quadruplets already occurs in training, and the three learned heads improve on it by $7$--$18\%$.

\paragraph{On statistical strength.} All $t$-tests are one-tailed and paired over five seeds, without multiple-comparison correction; with several VA metrics per domain, the seed-level $p$-values would not survive a Bonferroni-adjusted threshold. We therefore read the Euclid reductions as consistent directional evidence across two domains, three VA metrics and two scoring populations, supported by the bootstrap intervals above and by the ablation in Sec.~\ref{sec:ablation}, and we limit the claim to VA quality under controlled extraction rather than to the complete DimASQP task.

\paragraph{Comparison with LLM baselines.} The dataset paper~\cite{dimabsa2026} reports prompted and fine-tuned LLM baselines on the same splits. On \restaurant{}, Opinion-Guided reaches cF1 0.567 and exceeds all of them, including the strongest, fine-tuned Llama-3.3-70B at 0.505. On \laptop{} its 0.251 is on par with the best fine-tuned baseline at 0.248 and below the prompted Kimi~K2 and one-shot GPT-5~mini baselines, which reach 0.280--0.284. The weaker \laptop{} result reflects the much lower extraction coverage visible in Table~\ref{tab:main}, which the VA head does not address.

\subsection{Ablation Study: The Main Driver of VA Gains}
\label{sec:ablation}

Opinion-Guided has two ingredients that could produce its VA gain: the prior-residual decomposition and the auxiliary prior supervision loss. We ask which of them is responsible.

\subsubsection{Disentangling Architecture vs.\ Supervision.}

We isolate the two factors on \restaurant{}, which serves here as a mechanism-analysis testbed: the four configurations in Table~\ref{tab:disentangle} cross the decomposition with the prior loss.

\begin{table}[t]
\centering\small
\caption{Architecture and prior supervision on \restaurant{} (five seeds); $\Delta$Euclid is relative to Plain-SP.}
\label{tab:disentangle}
\setlength{\tabcolsep}{3.5pt}
\begin{tabular}{@{}l cc cccc c@{}}
\toprule
\textbf{Configuration} & \textbf{Arch.} & \textbf{Prior} & \textbf{cF1} & \textbf{Euclid} & \multicolumn{2}{c}{\textbf{MAE}} & $\Delta$\textbf{Euclid} \\
\cmidrule(lr){6-7}
                       &                &                 &               &                  & \textbf{V} & \textbf{A} & \\
\midrule
Span-Pair VA (Plain-SP)  & SP & \texttimes & 0.565 & 0.877 & 0.537 & 0.643 & ---              \\
Span-Pair + Prior Loss   & SP & \checkmark & 0.564 & \textbf{0.851} & \textbf{0.519} & \textbf{0.623} & \textbf{$-$3.1\%} \\
OG w/o Prior Loss        & OG & \texttimes & 0.558 & 0.856 & 0.525 & 0.624 & $-$2.4\%         \\
\textbf{Opinion-Guided (full)} & OG & \checkmark & \textbf{0.567} & 0.852 & 0.524 & 0.620 & $-$2.9\%  \\
\bottomrule
\end{tabular}
\end{table}

Table~\ref{tab:disentangle} indicates that prior supervision is the main source of the observed gain. Adding the prior loss to Span-Pair reduces Euclid from 0.877 to 0.851 ($-3.1\%$) and V-MAE from 0.537 to 0.519. By comparison, removing the prior loss from OG yields a smaller Euclidean improvement of $2.4\%$ (0.856), suggesting that the decomposition itself provides a weaker inductive bias.

The near-identical Euclid of SP+Prior (0.851) and full OG (0.852), together with the similar cF1 across all four configurations (0.558--0.567), indicates that the auxiliary supervision accounts for most of the gain, while routing the prior into the final prediction adds little. The learned gate is $\sigma(\mathbf{g})\approx0.61$ in both dimensions and stable across seeds. It scales the residual alone: in Eq.~\eqref{eq:og} the prior enters with coefficient 1, so $\sigma(\mathbf{g})\approx0.61$ means a bounded correction on top of a prior that is always present.

The two configurations are equally interpretable as well: SP+Prior computes $\hat{\mathbf{y}}_{\text{prior}}$ with the same $\text{MLP}_{\text{prior}}(\mathbf{h}_o)$, and they differ only in whether the prior enters the final prediction. Because that routing leaves the metrics unchanged, we treat opinion-prior supervision as the contribution and the Opinion-Guided head as one way to realize it.

\paragraph{Prior-weight sensitivity.}
\label{sec:lambda}
We used a single $\lambda_p=0.3$ for every reported run. On a single-seed sweep of the \restaurant{} development set we varied $\lambda_p\in\{0,\allowbreak 0.1,\allowbreak 0.2,\allowbreak 0.3,\allowbreak 0.5,\allowbreak 1.0\}$: the model-selection score, the micro-F1 of the matrix head, stays within $0.772$--$0.785$ and is highest at $\lambda_p=1.0$. Since that score measures extraction, it leaves VA quality at the other values open, and a better weight may exist.

\subsection{Where Does the Gain Come From? Error Analysis}
\label{sec:erroranalysis}

To see where opinion-prior supervision helps, we compare the two heads that read both spans, on the quadruplets that both of them match. We bucket by opinion length, since the prior mean-pools the span and a longer span dilutes its sentiment-bearing tokens, and by gold valence, to check whether the prior helps across the whole scale rather than at one end of it. Bucket means are computed per seed and averaged over the five seeds (Table~\ref{tab:erroranalysis}).

\begin{table}[t]
\centering\small
\caption{Error analysis on the quadruplets that OG and Span-Pair (SP) both match; $\Delta$ = OG $-$ SP (negative favors OG); $\overline{n}$: mean bucket size per seed.}
\label{tab:erroranalysis}
\setlength{\tabcolsep}{4pt}
\begin{tabular}{@{}l rrrr rrrr@{}}
\toprule
 & \multicolumn{4}{c}{\restaurant{}} & \multicolumn{4}{c@{}}{\laptop{}} \\
\cmidrule(lr){2-5}\cmidrule(l){6-9}
\textbf{Bucket} & $\overline{n}$ & \textbf{SP} & \textbf{OG} & $\Delta$ & $\overline{n}$ & \textbf{SP} & \textbf{OG} & $\Delta$ \\
\midrule
\multicolumn{9}{@{}l}{\emph{opinion length}} \\
\quad 1 word   & 812 & 0.874 & 0.844 & $-$0.031 & 235 & 0.790 & 0.781 & $-$0.009 \\
\quad 2 words  & 256 & 0.826 & 0.818 & $-$0.008 &  76 & 0.707 & 0.696 & $-$0.010 \\
\quad 3+ words &  34 & 1.021 & 1.040 & $+$0.019 &   9 & 0.691 & 0.761 & $+$0.070 \\
\multicolumn{9}{@{}l}{\emph{gold valence}} \\
\quad $<5$     & 160 & 1.163 & 1.185 & $+$0.022 &  46 & 1.084 & 1.096 & $+$0.011 \\
\quad $5$--$6$ &  55 & 1.071 & 1.017 & $-$0.054 &  13 & 1.626 & 1.606 & $-$0.020 \\
\quad $\geq6$  & 886 & 0.801 & 0.771 & $-$0.030 & 261 & 0.678 & 0.670 & $-$0.007 \\
\bottomrule
\end{tabular}
\end{table}

\textbf{Gains concentrate on short opinions.} Single- and two-word opinions, which account for most matched quadruplets, improve in both domains, whereas the 3+ word bucket moves in the opposite direction. This is consistent with the proposed mechanism: the prior mean-pools the opinion span, so longer spans dilute sentiment-bearing tokens. The 3+ buckets are small ($\overline{n}=34$ and $9$), however, and their seed variance is larger than the observed effect, so we read this pattern as suggestive rather than conclusive.

\textbf{Mid-valence quadruplets gain most.} The largest improvements occur for $5\leq V<6$, with differences of $-0.054$ and $-0.020$ in the two domains. These cases may be less lexically obvious, which would make the opinion prior more useful. The bucket sizes are again small ($\overline{n}=55$ and $13$), so this observation should be read cautiously.

\textbf{Negative quadruplets do not benefit.} For $V<5$ the prior does not help in either domain ($+0.022$ and $+0.011$). We have no controlled explanation; one possibility is that negative opinions here are more often multi-word or figurative, such as ``\emph{not worth the money},'' for which mean pooling weakens the prior. Because the direction is the same in both domains, we retain this as an empirical boundary of the method.

\paragraph{Does the gate collapse, and does the prior really read the opinion?}
The next two questions concern the internal behavior of the head. The original checkpoints were not retained, so we retrained all five seeds with the same hyperparameters and the same effective batch size, on a replacement GPU that required a different batch and accumulation split. These runs reproduce the reported behavior closely (cF1 $0.554\pm0.015$ vs.\ 0.567, Euclid $0.865\pm0.025$ vs.\ 0.852, $1125\pm50$ matched quadruplets vs.\ about 1168), so the analyses below are supporting rather than primary evidence.%

\emph{Gate.} The learned gate converges to $\sigma(\mathbf{g})=0.613\pm0.004$ for V and $0.614\pm0.003$ for A across the five seeds. It stays well above 0 in every seed, so the residual remains active alongside the prior, which always enters with coefficient 1. The value is close to the initialization $\sigma(0.5)\approx0.62$ and all seeds move slightly in the same direction, so we read the gate as stable and non-degenerate rather than as evidence of strong optimization away from its starting point.

\emph{Does the prior use the opinion span?} A decomposition trained against a single target is not identifiable, so the prior could in principle carry little opinion-specific information.

We test this by re-pointing the opinion indices at inference: the aspect span is kept and the opinion indices are replaced by those of another annotated opinion in the same batch that fits inside the recipient sentence. Only the indices move, so $\mathbf{h}_o$ pools a different region of the same sentence.

Across all 2,129 test quadruplets, the prior prediction degrades by $48.5\%$ in Euclid (0.977 $\rightarrow$ 1.451), slightly more than the final prediction ($47.5\%$). Every seed degrades on both signals, with across-seed standard deviations of the increase of 0.088 and 0.072, respectively. The prior is therefore strongly conditioned on the selected span rather than acting as a near-constant offset.

This does not yet show that the prior relies on opinion spans specifically. As a control we re-point instead to a length-matched random in-sentence region: on four checkpoints from a separate retraining at the original batch composition, the two perturbations degrade the prior by $48.6\%$ and $51.0\%$, with no significant difference ($p=0.21$); one run stopped before early stopping, and excluding it leaves this unchanged ($48.6\%$ vs.\ $50.3\%$). The prior therefore depends on the span it pools, but not specifically on opinions; that the opinion span is the right supervision target follows from the ablation in Sec.~\ref{sec:ablation}.

\paragraph{Does the additive residual actually saturate?}
Unlike the sigmoid-bounded baselines, the sum in Eq.~\eqref{eq:og} can leave $[1,9]$ and be clamped, which would produce boundary outputs and zero gradients. We audited all 45,450 predicted quadruplets of the 30 runs behind Table~\ref{tab:main} (three heads, two domains, five seeds). Since \texttt{clamp} maps out-of-range values exactly onto 1.0 or 9.0, an exact-boundary scan detects every activation, and the proportion at a boundary is $0.000\%$ for every head, domain and seed. On \restaurant{}, Opinion-Guided predictions span $1.37$--$8.59$ for valence and $4.34$--$8.72$ for arousal, so the closest prediction sits 0.28 from a boundary on an 8-unit scale. The clamp never fires here, although saturation could still matter on data with more extreme annotations.

\paragraph{Efficiency and scope of the control.}
\label{sec:discussion}
The OG head adds 197K parameters to the 623K-parameter Span-Pair MLP, giving 820K parameters in total, or approximately 0.45\% of the 184M-parameter encoder. The observed gain therefore does not appear to arise simply from substantially increased capacity.

One caveat remains: ``same extraction architecture'' is a design-level control rather than a guarantee of completely isolated optimization, because the shared encoder allows indirect gradient interactions between the VA head and extraction.

\section{Conclusion}
\label{sec:conclusion}

We investigate \emph{opinion-prior supervision} for VA prediction on two English domains for DimABSA, holding the One-ASQP extraction architecture fixed across all compared methods, and instantiate this idea as the Opinion-Guided VA head.  Our results show that \textbf{opinion-prior supervision is the primary source of improvement}: explicitly supervising the opinion-derived prior yields consistent Euclidean distance reductions over the token-level baseline in both domains, amounting to 3.4\% on \restaurant{} and 7.5\% on \laptop{} on population-controlled sets, with seed-level $p=0.070$ and $p<0.001$, respectively, and bootstrap intervals at the quadruplet level excluding zero in both cases.  A controlled ablation further isolates the source of this gain: SP+Prior nearly matches the full OG model (Euclid 0.851 vs.\ 0.852), indicating that the improvement stems from the supervision signal itself rather than from the architectural decomposition alone.  Because end-to-end cF1 differences remain modest across methods, we treat cF1 as a secondary metric and focus our central claim on improvements in VA prediction quality.

\paragraph{Limitations.} Two caveats bound the numbers reported here. First, extraction thresholds were tuned on the test split for each method and seed, so absolute cF1 values, and the matched sets they determine, are optimistic; the population-controlled re-analysis mitigates this by equalizing the population across heads within each seed, keeping the between-head comparison fair. Second, the VA head is trained on gold spans but applied to predicted spans at inference, so its accuracy is contingent on extraction quality. Beyond these, several design choices are worth noting: the prior/residual split is not uniquely identified, the gate is global rather than example-dependent, and the squared-error objective treats VA annotations as noise-free. The study is also scoped to two English domains under a single extractive backbone. Extending opinion-prior supervision to generative, multilingual, and implicit-opinion settings is a natural direction for future work.

\iflatexml
\subsubsection*{\ackname}
\else
\begin{credits}
\subsubsection{\ackname}
\fi
{%
This work was financially supported by the Research Task Assignment Project and the Open Research Fund from Guangdong Laboratory of Artificial Intelligence and Digital Economy (Shenzhen) (No. GML-26420015, No. GML-KF-24-02), the Scientific Research Capacity Enhancement Program for Key Construction Disciplines in Guangdong Province (No. 2024ZDJS063), the AI Innovation and Application Joint Research Institute, Shenzhen Technology University (No. 20261064010117), and the Stable Support Program of Universities in Shenzhen (No. 20231129211559001).
}

\iflatexml
\subsubsection*{\discintname}%
\else
\subsubsection{\discintname}%
\fi{} The authors have no competing interests to declare that are relevant to the content of this article.

\iflatexml\else\end{credits}\fi

\end{document}